\documentclass{article}

\usepackage[T1]{fontenc}
\usepackage{array}
\usepackage{graphicx}
\usepackage{amsmath}
\usepackage{siunitx}
\usepackage[margin=1in]{geometry}
\usepackage{subcaption}
\usepackage{hyperref}
\usepackage{float}
\usepackage{placeins}

\graphicspath{{figures/}}

\title{\textbf{A Geometric and Vertical Assessment of GlobalBuildingAtlas Against 3D BAG in the Netherlands}}

\author{\texorpdfstring{%
\begin{tabular}{@{}>{\centering\arraybackslash}p{0.31\textwidth}@{\hspace{0.02\textwidth}}>{\centering\arraybackslash}p{0.31\textwidth}@{\hspace{0.02\textwidth}}>{\centering\arraybackslash}p{0.31\textwidth}@{}}
{\large\bfseries Farnia Ayati} & {\large\bfseries Daniel Khosravi} & {\large\bfseries Abass Azari} \\[3pt]
{\small AI/ML innovation Expert} & {\small AI/ML innovation MLOps Expert} & {\small AI/ML innovation Manager} \\[2pt]
{\footnotesize\itshape NAK \textbar{} Telecom Company} & {\footnotesize\itshape NAK \textbar{} Telecom Company} & {\footnotesize\itshape NAK \textbar{} Telecom Company} \\[2pt]
{\footnotesize farnia.ayati804@gmail.com} & {\footnotesize d.kh@outlook.com} & {\footnotesize Abbas.Azari@researcher.sharif.edu} \\
{\footnotesize farnia.ayati@nak-mci.ir} & {\footnotesize danial.khosravi@nak-mci.ir} & {\footnotesize Abbas.Azari@nak-mci.ir}
\end{tabular}
}{Farnia Ayati, Daniel Khosravi, Abass Azari}}

\date{}

\begin{document}

\maketitle

% =========================================================
\section{Abstract}
% =========================================================

The growing availability of large-scale three-dimensional building datasets has created new opportunities for urban analysis, digital twin development, and various geospatial applications. Despite these advances, differences in data sources, geometric representations, acquisition timelines, and height estimation techniques can lead to inconsistencies that make cross-dataset comparisons challenging.

This study investigates the geometric and vertical consistency of the GlobalBuildingAtlas (GBA) by comparing it with the Dutch 3D BAG dataset. The assessment focuses on two urban areas in the Netherlands, Amsterdam and Utrecht, comprising 474,635 reference building records. Geometric correspondence is examined using polygon-based spatial matching and group-level metrics, including Intersection over Union (IoU), precision, recall, and F1-score. Beyond measuring spatial overlap, the analysis explores differences in building representation through one-to-one, many-to-one, one-to-many, and many-to-many matching configurations, alongside unmatched features. Vertical consistency is evaluated by analysing building-height differences using Mean Absolute Error (MAE) and Root Mean Square Error (RMSE).

Following data preprocessing, GBA contains 512,325 building records, corresponding to a 7.94\% higher building count than the 3D BAG reference dataset. Considering geometric overlap, matching structures, and vertical discrepancies together provides a broader understanding of how consistently the two datasets represent the built environment. It is important to emphasize that the reported results describe agreement between datasets rather than independently established absolute accuracy in building geometry or height.

Overall, the findings highlight the limitations of evaluating global building products through a single indicator, such as total building count or footprint overlap. They also emphasize the need to account for differences in height definitions, data origins, and temporal coverage when interpreting cross-dataset results and determining the suitability of global building datasets for urban-scale applications.

\textbf{Keywords:} 3D building models; GlobalBuildingAtlas; 3D BAG; building footprints; geometric agreement; height estimation; spatial matching; H3; urban density.

% =========================================================
\section{Introduction}
% =========================================================

{\emergencystretch=1em
Three-dimensional building datasets have become an increasingly important foundation for contemporary geospatial analysis. A wide range of applications, including urban digital twins, solar energy potential assessment, building energy modelling, emergency response planning, and smart city development, depend on reliable information about building footprints and vertical characteristics.

As the availability of large-scale building data continues to expand, different methods and frameworks have emerged for representing the built environment. These include nationally maintained cadastral databases, building reconstruction approaches based on airborne laser scanning, and global mapping initiatives that use machine learning techniques. Although these approaches aim to describe the same physical environment, they differ in their data sources, modelling strategies, and levels of detail.

The Netherlands offers a particularly suitable setting for examining these differences, given the coexistence of detailed national building information and globally generated building datasets. One important example is the 3D BAG dataset, which provides detailed three-dimensional building models across the country. It combines building information from the Dutch cadastral registration system (\textit{Basisregistratie Adressen en Gebouwen}, BAG) with elevation data obtained from the \textit{Actueel Hoogtebestand Nederland} (AHN). The dataset supports multiple levels of detail and includes both geometric and vertical building attributes.

By comparison, the GlobalBuildingAtlas (GBA) is designed to provide building information at a global scale. It contains building polygons, estimated heights, and Level of Detail 1 (LoD1) building models generated through large-scale processing of optical satellite imagery. Its worldwide coverage makes it a valuable resource for urban analysis, particularly in areas where detailed national building datasets are limited or unavailable.

However, the availability of both datasets does not necessarily mean that their geometric and vertical information can be used interchangeably. Differences in building representation, spatial resolution, data acquisition periods, and height definitions may affect the degree to which the datasets correspond to one another. These variations are particularly relevant when selecting a building dataset for applications that require consistent geometric or height information. A systematic quantitative comparison against a consistent reference framework is therefore needed to better understand the nature and extent of these differences.

In this context, the present study examines the geometric and vertical agreement of the GlobalBuildingAtlas (GBA) with the Dutch 3D BAG dataset in two Dutch urban areas: Amsterdam and Utrecht. Rather than assuming that 3D BAG represents error-free ground truth, this study treats it as a detailed national reference framework against which the geometric, structural, and vertical consistency of GBA can be evaluated.

The main contributions of this study are as follows:

\begin{enumerate}
    \item \textbf{Geometric and vertical evaluation:} An assessment of the global building dataset GBA using 3D BAG as a common national reference framework.
    \item \textbf{Footprint correspondence analysis:} An investigation of building footprint agreement through polygon-based spatial matching and group-level geometric evaluation metrics.
    \item \textbf{Building relationship analysis:} An examination of structural differences between datasets, covering one-to-one, many-to-one, one-to-many, and many-to-many building relationships, as well as unmatched features.
    \item \textbf{Vertical consistency assessment:} An evaluation of height agreement based on dataset-specific height attributes and their documented definitions.
    \item \textbf{Reproducible evaluation workflow:} The development of a systematic workflow for examining the geometric, structural, and vertical consistency of a global building dataset across two distinct urban environments in the Netherlands.
\end{enumerate}
\par}

% =========================================================
\section{Related Work and Dataset Background}
% =========================================================

\subsection{3D BAG}

The 3D BAG dataset is a national three-dimensional building database that covers the Netherlands. It integrates building geometries from the Dutch cadastral registration system (\textit{Basisregistratie Adressen en Gebouwen}, BAG) with elevation data provided by the \textit{Actueel Hoogtebestand Nederland} (AHN).

The dataset offers building representations at multiple levels of detail and includes a range of geometric and height-related attributes. Its vertical information covers both ground elevation and roof height statistics. Ground elevations are estimated from nearby AHN ground points, whereas roof height statistics are obtained from reconstructed three-dimensional building models.

In this study, 3D BAG serves as the national reference dataset for assessing both the geometric correspondence and vertical agreement of building representations in the GlobalBuildingAtlas.

\subsection{GlobalBuildingAtlas}

The GlobalBuildingAtlas (GBA) is a global building dataset developed to provide consistent building information across different geographic regions. It includes building footprint polygons, height estimates, and Level of Detail 1 (LoD1) three-dimensional building models.

GBA is produced through large-scale machine learning workflows that use optical satellite imagery as their primary data source. Its global coverage offers considerable potential for applications that require building information across multiple countries and regions, particularly where detailed national datasets may not be available.

This study examines the local performance of GBA in two Dutch cities, Amsterdam and Utrecht, by comparing its building representations with those available in the 3D BAG dataset.

% =========================================================
\section{Study Area and Datasets}
% =========================================================

\subsection{Study Area}

This study examines two major urban areas in the Netherlands: Amsterdam and Utrecht. Together, the selected study areas cover a combined bounding-box extent of approximately \SI{553.51}{\kilo\meter^2}.

The two cities offer contrasting urban settings, encompassing densely built historical centres, established residential neighbourhoods, and more sparsely developed suburban areas. This variation provides an opportunity to assess building representations across different urban environments.

Within the selected study area, the 3D BAG reference dataset comprises a total of 474,729 building records before the minimum footprint area filter.

\begin{figure}[htbp]
    \centering
    \includegraphics[width=\linewidth]{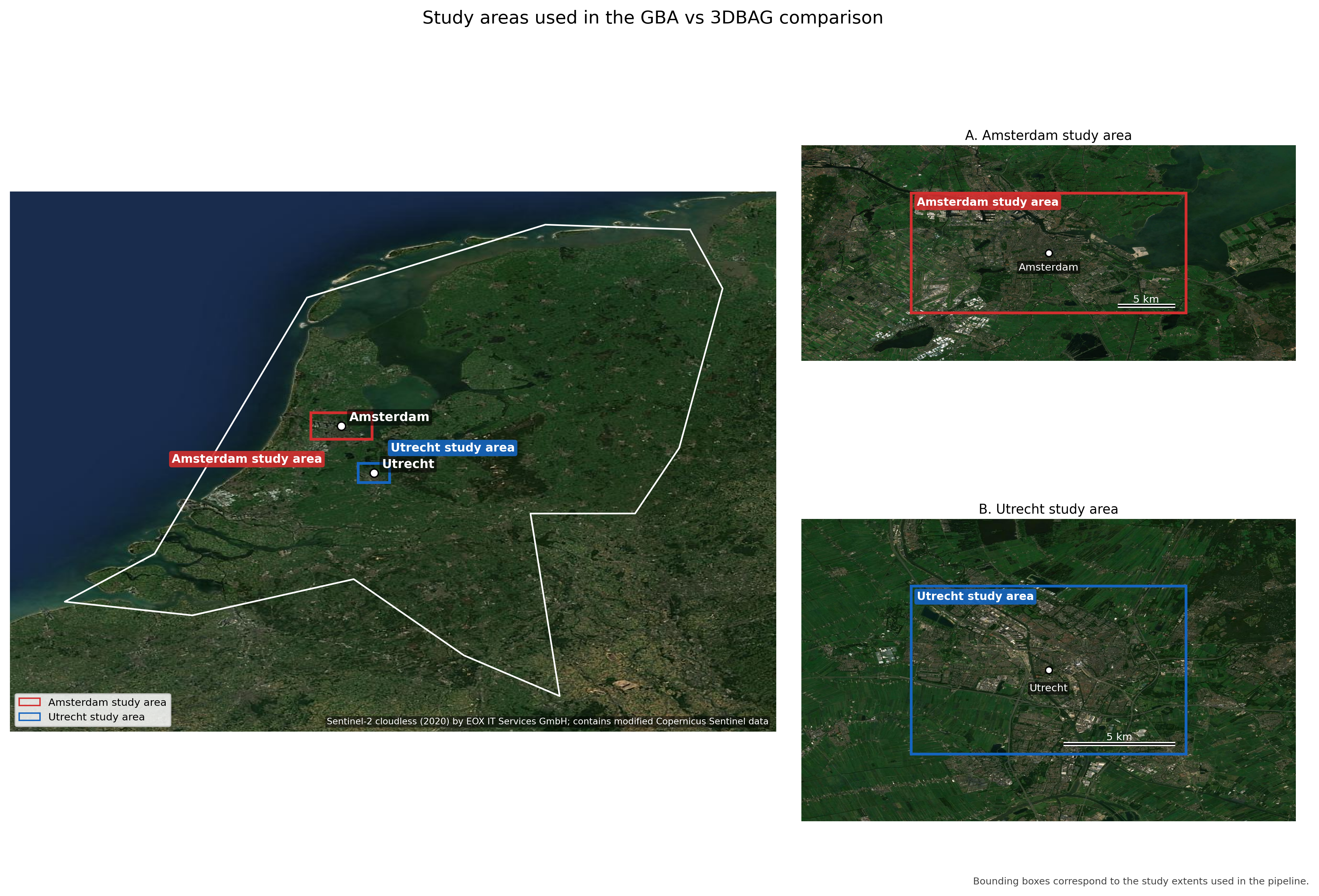}
    \caption{Study areas used in the comparison: Amsterdam and Utrecht, with a national context map and satellite insets. Bounding boxes correspond to the study extents used in the pipeline.}
    \label{fig:study_areas}
\end{figure}

\subsection{Dataset Overview}

The analysis is based on two building datasets: the Dutch 3D BAG and the GlobalBuildingAtlas (GBA). Although both datasets describe building features, they differ in their geographical coverage, data sources, and intended roles within this study. Table~\ref{tab:datasets} provides a brief overview of the datasets and their respective functions in the comparison.

\begin{table}[htbp]
    \centering
    \caption{Overview of the geospatial building datasets used in this study.}
    \label{tab:datasets}
    \begin{tabular}{lll}
        \hline
        \textbf{Dataset} & \textbf{Role} & \textbf{Description} \\
        \hline
        3D BAG & Reference & National three-dimensional building dataset \\
        GlobalBuildingAtlas & Comparison & Global building dataset derived from satellite imagery \\
        \hline
    \end{tabular}
\end{table}

To ensure a consistent basis for comparison, both datasets were extracted for the same geographical extent and converted into GeoJSON format. This common vector representation enabled the subsequent spatial analysis and comparison of building features.

The GBA data were retrieved from the GlobalBuildingAtlas repositories hosted on Hugging Face. Spatial tiles corresponding to the selected study area were identified using the study-area boundaries and then processed to produce a consistent vector dataset suitable for comparison with 3D BAG.

Following data extraction and preprocessing, the resulting feature counts for both datasets are presented in Table~\ref{tab:building_counts}.

\begin{table}[htbp]
    \centering
    \caption{Number of building features in each dataset (3D BAG before minimum footprint area filtering).}
    \label{tab:building_counts}
    \begin{tabular}{lr}
        \hline
        \textbf{Dataset} & \textbf{Building Count} \\
        \hline
        3D BAG & 474,729 \\
        GlobalBuildingAtlas (GBA) & 512,325 \\
        \hline
    \end{tabular}
\end{table}

Throughout this study, 3D BAG is used as the common reference framework for examining the geometric, structural, and vertical agreement of GBA. The resulting comparison provides the basis for investigating differences in building representation between the two datasets.

\begin{figure}[htbp]
    \centering
    \includegraphics[width=\linewidth]{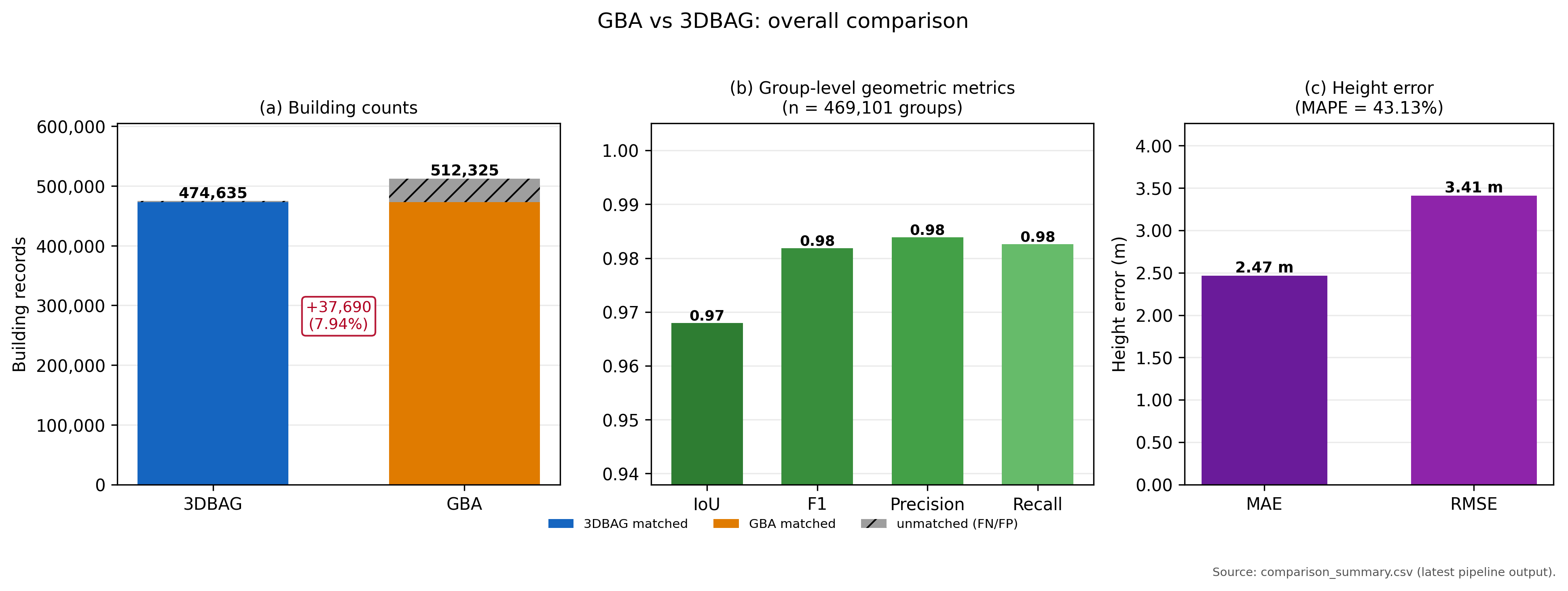}
    \caption{Overall comparison between GBA and 3DBAG: (a) building counts, (b) group-level IoU, F1, precision, and recall, and (c) building-height MAE, RMSE, and MAPE. Values correspond to the WFS-derived all-parts run with 469,101 matched groups; GBA heights are systematically compared against the 3DBAG LoD1.2 reference.}
    \label{fig:overall_comparison}
\end{figure}

% =========================================================
\section{Methodology}
% =========================================================

The proposed comparative framework is organized into four principal stages: data harmonization, spatial matching, geometric evaluation, and vertical error analysis. In addition to these stages, a spatial aggregation analysis is conducted to investigate how geometric and vertical agreement varies across urban environments with different levels of building density.

\subsection{Data Harmonization}

Before conducting the comparison, both datasets were prepared in a consistent vector format, with building footprints represented as polygons. To ensure spatial compatibility and enable reliable geometric operations, all data were transformed into the Dutch national projected coordinate reference system, EPSG:28992 (RD New). Working within a shared projected coordinate system allows spatial measurements, particularly area calculations and distances, to be expressed in metric units.

The building geometries were subsequently inspected and filtered according to the minimum area criteria defined in the processing workflow. The applied configuration specified a minimum building footprint area of \SI{1.0}{\meter^2} and a minimum intersection area threshold of \SI{0.5}{\meter^2}. After applying the minimum footprint area filter, 94 3DBAG records were excluded from the matched comparison, leaving 474,635 reference buildings.

The reference dataset used in this analysis corresponds to 3D BAG release v2025.09.03. The GlobalBuildingAtlas (GBA) data were retrieved from the official GBA.LoD1 repository hosted on Hugging Face (\texttt{zhu-xlab/GBA.LoD1}), accessed on [verified access date]. Further information about the GBA dataset is provided by Zhu et al. (2025).

The spatial tiles covering Amsterdam and Utrecht were selected according to the geographical extent of the study areas. These tiles were then processed and prepared for the subsequent geometric and vertical comparisons. The corresponding repository and release details are documented in the references to maintain data provenance and support the reproducibility of the workflow.

\subsection{Spatial Matching}

The spatial matching procedure was designed to identify areas of intersection between building footprints in the reference and comparison datasets. Rather than imposing a strict one-to-one correspondence between individual buildings, the procedure identifies connected groups of overlapping features. This approach makes it possible to account for differences in how buildings are divided, merged, or represented across the two datasets.

Each matching group was categorized according to the number of reference and comparison features it contained. Four types of relationships were examined: one-to-one, many-to-one, one-to-many, and many-to-many. These categories provide a way to describe structural differences between the datasets. For example, a one-to-many relationship occurs when a single reference building overlaps with several comparison polygons, while a many-to-one relationship occurs when multiple reference buildings overlap with a single comparison polygon.

The same matching procedure was applied throughout the GBA--3D BAG comparison. Prior to matching, polygons with an area below \SI{1.0}{\meter^2} were excluded. A pair of polygons was considered a potential match only if their intersection area reached or exceeded \SI{0.5}{\meter^2}. Candidate pairs were then retained when at least one of the following conditions was met:

\begin{enumerate}
    \item \textbf{Pairwise Intersection over Union (IoU):} The IoU between the two polygons was greater than or equal to 0.10.
    \item \textbf{Containment overlap:} The containment overlap reached at least 0.50. This measure was defined as the larger of the two intersection-to-area ratios, calculated using the reference polygon area and the comparison polygon area, respectively.
    \item \textbf{Centroid-based auxiliary criterion:} The distance between the polygon centroids did not exceed \SI{10}{\meter}, at least one footprint centroid was located inside or on the boundary of the other polygon, and the pairwise IoU was at least 0.05.
\end{enumerate}

Following candidate-pair selection, the retained correspondences were connected to construct overlap groups. For each group, a group-level IoU was calculated by comparing the union of all reference polygons with the union of all comparison polygons belonging to that group. This group-based calculation provides a measure of the overall spatial agreement between the two sets of building footprints, rather than evaluating each polygon pair in isolation.

Matching groups with a group-level IoU below 0.10 and a maximum pair-level containment overlap below 0.50 were identified as low-quality matching groups. However, these groups were retained within the matched set rather than being removed from the analysis.

Two distinct thresholds of 0.10 were therefore applied for different purposes. \texttt{PAIR\_IOU\_MIN} was used to determine whether an individual candidate pair could be retained, whereas \texttt{IOU\_FN\_THRESHOLD} was used to flag low-quality matching groups. Importantly, the latter threshold was not used to determine false-negative classifications.

False positives and false negatives were identified independently according to the absence of qualifying candidate pairs. A reference building was classified as a false negative when it had no qualifying match in the comparison dataset. Conversely, a comparison polygon was classified as a false positive when no qualifying reference building could be identified.

Based on these relationships, the resulting matching categories were defined as follows:

\begin{itemize}
    \item \textbf{One-to-one:} A single reference building is associated with a single comparison building.
    \item \textbf{Many-to-one:} Multiple reference buildings overlap with one comparison building.
    \item \textbf{One-to-many:} A single reference building overlaps with multiple comparison buildings.
    \item \textbf{Many-to-many:} Multiple reference and comparison buildings are connected within the same overlap group.
    \item \textbf{False negative:} A reference building has no qualifying match in the comparison dataset.
    \item \textbf{False positive:} A comparison building has no qualifying match in the reference dataset.
\end{itemize}

% =========================================================
% Matching Examples
% =========================================================

\begin{figure}[H]
    \centering
    \includegraphics[
        width=\linewidth,
        height=0.32\textheight,
        keepaspectratio
    ]{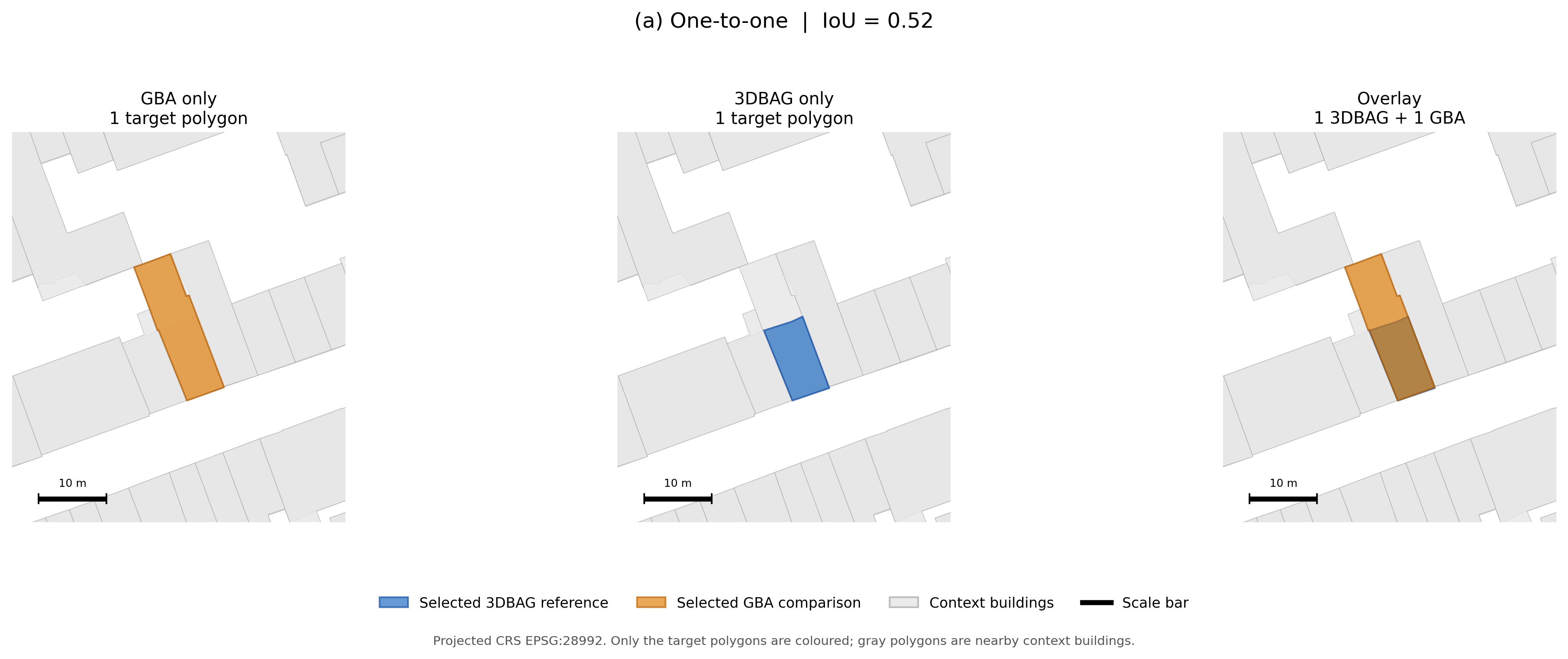}
    \caption{Example of a one-to-one match between one 3DBAG reference building and one GBA comparison building (IoU = 0.52). The three panels show GBA only, 3DBAG only, and the overlay; grey polygons are nearby context buildings.}
    \label{fig:matching_one_to_one}
\end{figure}

\begin{figure}[H]
    \centering
    \includegraphics[
        width=\linewidth,
        height=0.32\textheight,
        keepaspectratio
    ]{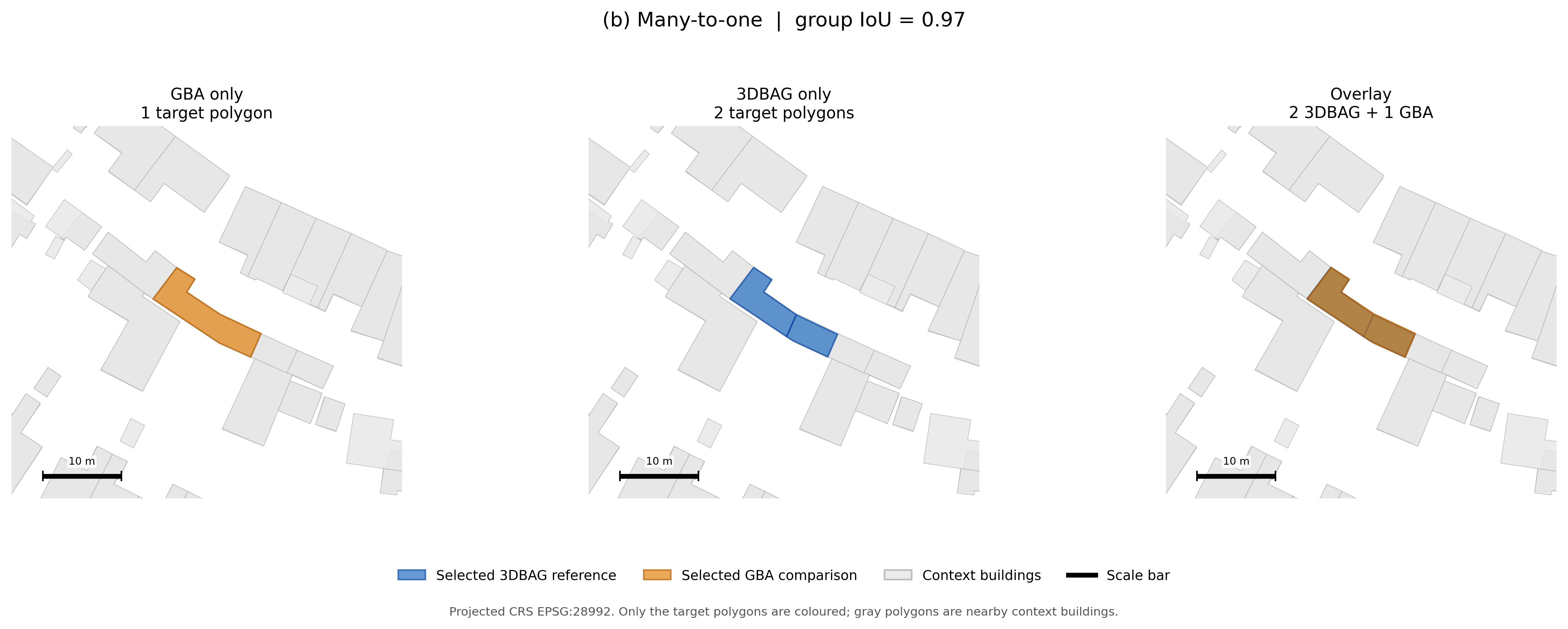}
    \caption{Example of a many-to-one match in which two 3DBAG reference buildings are represented by one GBA comparison polygon (group IoU = 0.97). The three panels show GBA only, 3DBAG only, and the overlay; grey polygons are context buildings.}
    \label{fig:matching_many_to_one}
\end{figure}

\begin{figure}[H]
    \centering
    \includegraphics[
        width=\linewidth,
        height=0.32\textheight,
        keepaspectratio
    ]{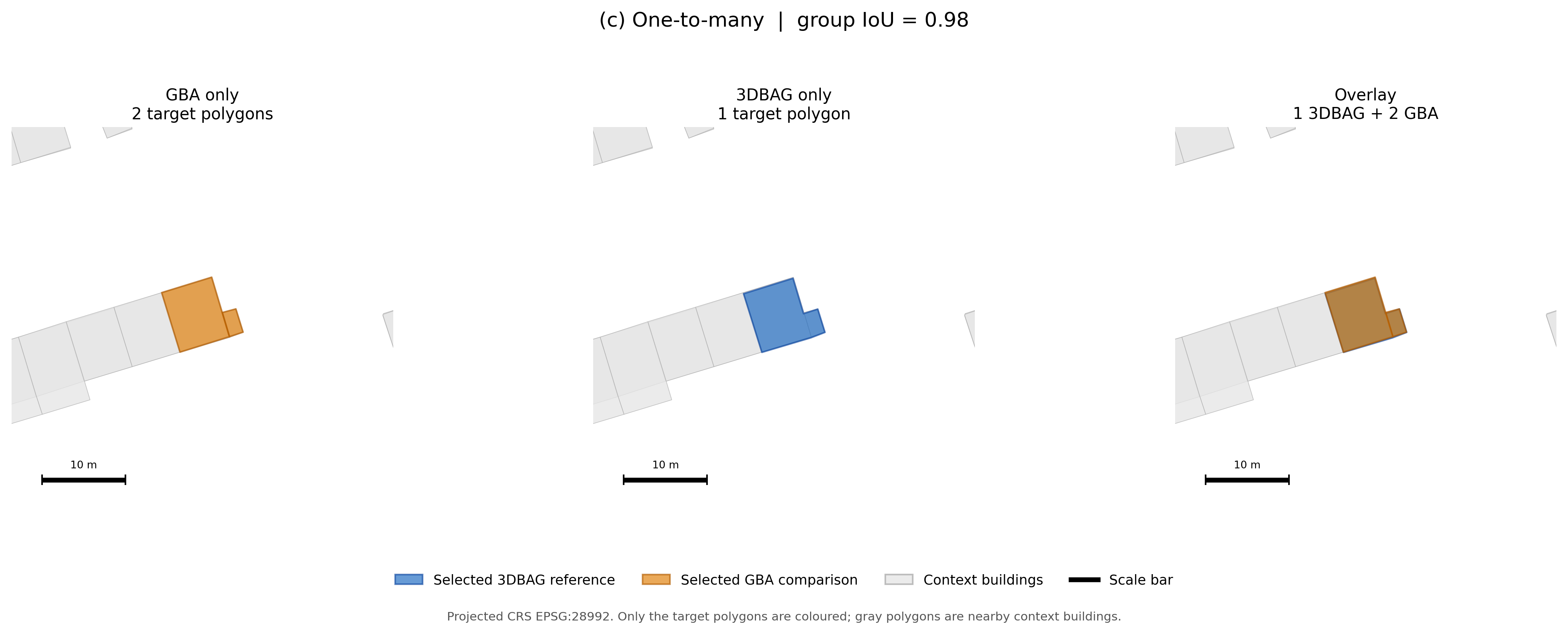}
    \caption{Example of a one-to-many match in which one 3DBAG reference building is represented by two GBA comparison polygons (group IoU = 0.98). The three panels show GBA only, 3DBAG only, and the overlay; grey polygons are context buildings.}
    \label{fig:matching_one_to_many}
\end{figure}

\begin{figure}[H]
    \centering
    \includegraphics[
        width=\linewidth,
        height=0.32\textheight,
        keepaspectratio
    ]{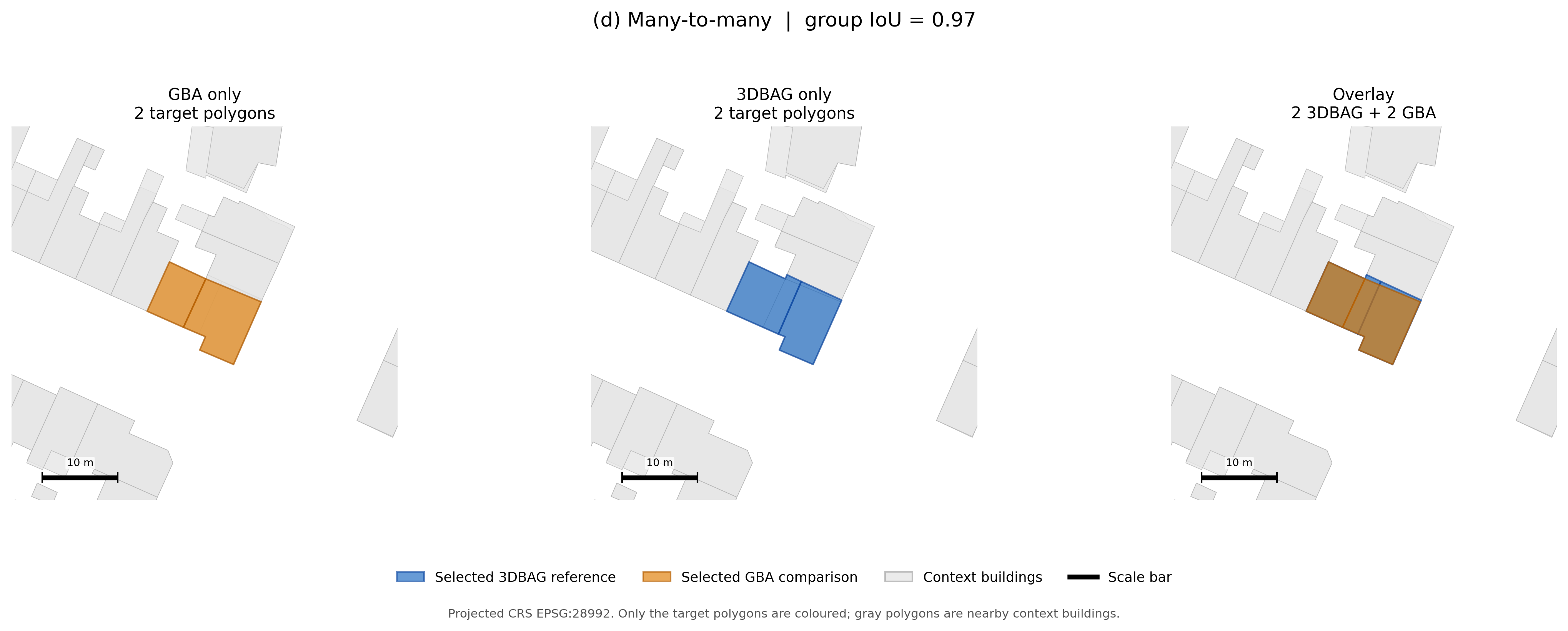}
    \caption{Example of a many-to-many match in which two 3DBAG reference buildings and two GBA comparison polygons form one overlap group (group IoU = 0.97). The three panels show GBA only, 3DBAG only, and the overlay; grey polygons are context buildings.}
    \label{fig:matching_many_to_many}
\end{figure}

\begin{figure}[H]
    \centering
    \includegraphics[
        width=\linewidth,
        height=0.32\textheight,
        keepaspectratio
    ]{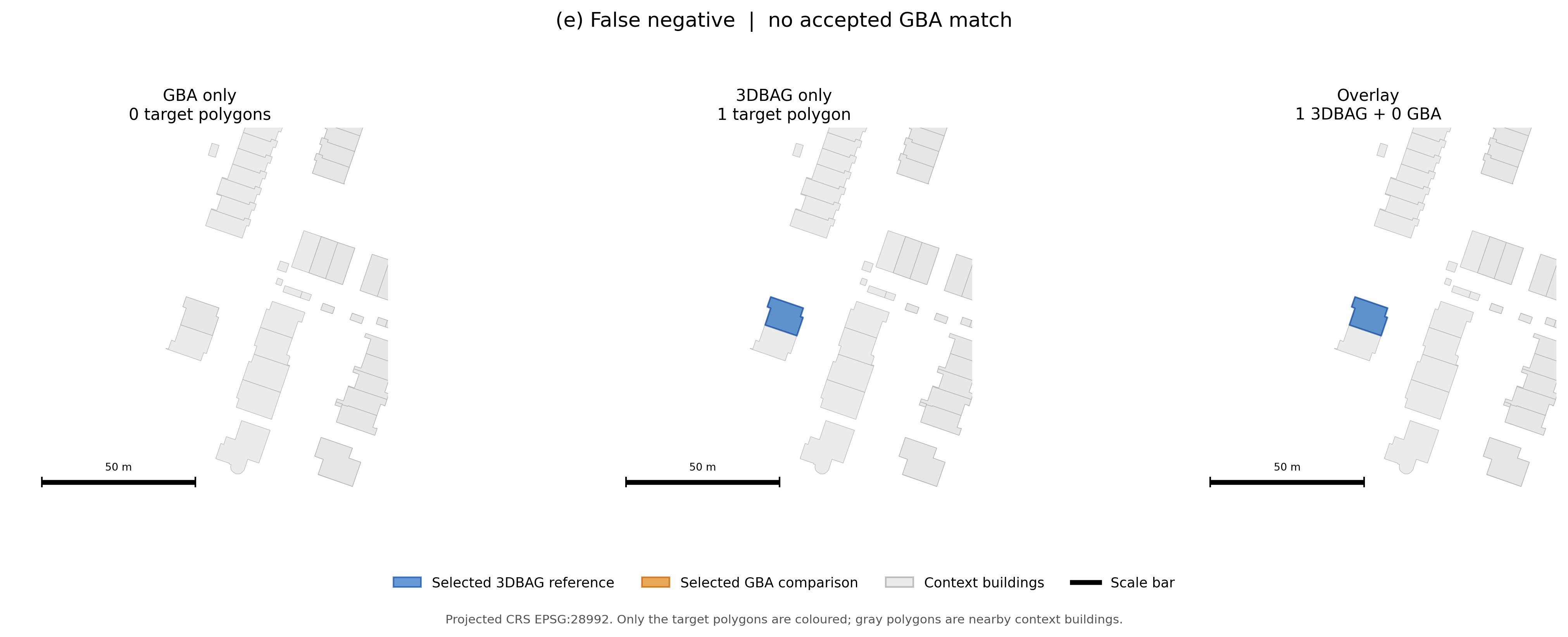}
    \caption{Example of a false negative: a 3DBAG reference building with no accepted GBA match. The GBA-only panel contains no target polygon, while the 3DBAG-only and overlay panels show the missed reference building. Grey polygons are nearby context buildings.}
    \label{fig:matching_false_negative}
\end{figure}

\begin{figure}[H]
    \centering
    \includegraphics[
        width=\linewidth,
        height=0.32\textheight,
        keepaspectratio
    ]{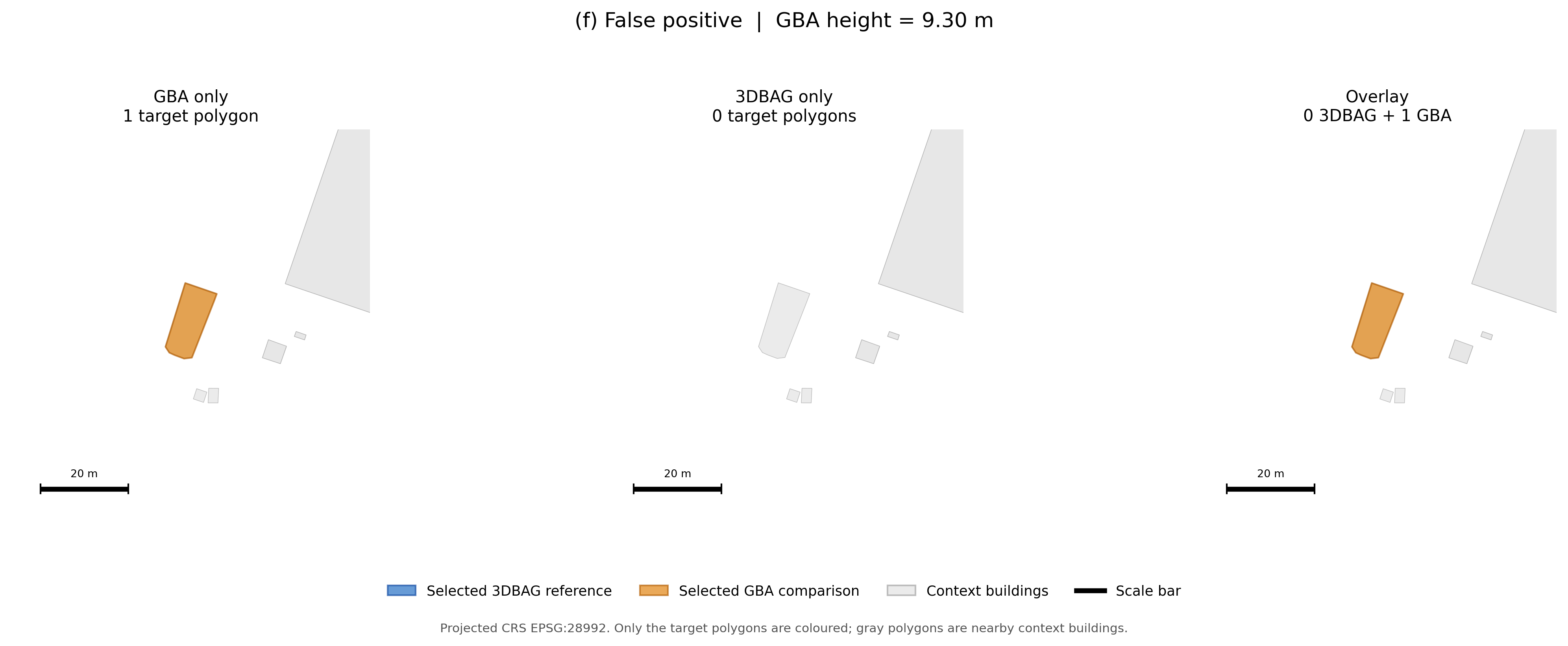}
    \caption{Example of a false positive: a GBA building with no accepted 3DBAG match (GBA height = 9.30 m). The 3DBAG-only panel contains no target polygon, while the GBA-only and overlay panels show the extra GBA building. Grey polygons are nearby context buildings.}
    \label{fig:matching_false_positive}
\end{figure}

\FloatBarrier

The six matching categories are illustrated through representative examples in Figures~\ref{fig:matching_one_to_one}--\ref{fig:matching_false_positive}. Each figure presents the spatial relationship between GBA and 3D BAG using three complementary views: the GBA geometry, the 3D BAG geometry, and an overlay showing their spatial correspondence. Together, these examples help clarify how the matching procedure identifies different building relationships and distinguishes matched features from unmatched ones.

\subsection{Geometric Evaluation}

The geometric agreement between the two datasets was assessed for each matched group using the polygon-based Intersection over Union (IoU) metric. Evaluating overlap at the group level makes it possible to account for situations in which several polygons in one dataset correspond to a single polygon or a collection of polygons in the other. As a result, the aggregate statistics describe the mean geometric agreement across matching groups, rather than treating every individual building polygon as an independent observation.

In addition to IoU, precision, recall, and F1-score were calculated at the matching-group level, following the spatial matching procedure described in the previous section. These indicators provide complementary information about geometric correspondence within the identified groups. However, their interpretation is specific to the matching framework adopted in this study. They should not automatically be understood as conventional object-detection metrics unless the underlying matching and classification rules are consistent with that interpretation.

For each matching group, the group-level IoU is calculated as:

\begin{equation}
    IoU(A,B)=\frac{|A\cap B|}{|A\cup B|}
\end{equation}

where $A$ and $B$ denote the union geometries of the reference and comparison polygons within the same matching group, respectively.

The IoU value ranges from 0 to 1. A value closer to 1 indicates a greater degree of spatial overlap between the two geometries, whereas a value closer to 0 represents limited geometric correspondence.

\subsection{Vertical Evaluation}

The vertical comparison was carried out using the corresponding building-height attributes available in GBA and 3D BAG. Since the two datasets do not necessarily derive their height information using identical definitions, the selected attributes were determined according to the height representations provided by each dataset.

For the 3D BAG reference, building height was calculated from the LoD1.2 site geometry as the difference between roof elevation ($z_{\text{roof}}$) and base elevation ($z_{\text{base}}$). The corresponding height value for GBA was taken directly from its LoD1 height attribute. Consequently, the analysis compares the dataset-specific building height representations rather than relying directly on the maximum roof-height statistic.

For each evaluated matching group, the vertical difference was defined as:

\begin{equation}
    e_i = H_{\text{comparison},i} - H_{\text{reference},i}
\end{equation}

where $H_{\text{comparison},i}$ represents the GBA height and $H_{\text{reference},i}$ represents the corresponding 3D BAG reference height for group $i$.

The overall vertical differences were summarized using two statistical measures: Mean Absolute Error (MAE) and Root Mean Square Error (RMSE). Both metrics quantify the magnitude of the differences between the selected height attributes. They should therefore be interpreted as measures of inter-dataset vertical disagreement, rather than independent assessments of absolute building-height accuracy.

The Mean Absolute Error is expressed as:

\begin{equation}
    MAE=\frac{1}{N}\sum_{i=1}^{N}|e_i|
\end{equation}

The Root Mean Square Error is calculated as:

\begin{equation}
    RMSE=\sqrt{\frac{1}{N}\sum_{i=1}^{N}e_i^2}
\end{equation}

where $N$ denotes the number of evaluated matching groups and $e_i$ is the vertical difference associated with group $i$.

\begin{table}[htbp]
    \centering
    \caption{Height attributes and their corresponding definitions in the evaluated datasets.}
    \label{tab:height_definitions}
    \begin{tabular}{lll}
        \hline
        \textbf{Dataset} & \textbf{Height attribute used} & \textbf{Height definition} \\
        \hline
        3D BAG & $z_{\text{roof}} - z_{\text{base}}$ & LoD1.2 site height \\
        GBA & GBA LoD1 height attribute & Dataset-provided building height \\
        \hline
    \end{tabular}
\end{table}

\subsection{H3 Hierarchical Geospatial Indexing System}

The Hierarchical Hexagonal Geospatial Indexing System (H3) is an open-source spatial indexing framework developed by Uber Technologies. It divides the Earth's surface into a hierarchical grid composed primarily of hexagonal cells, together with a small number of pentagonal cells. Each cell is associated with a unique spatial index, allowing geographical locations and spatial datasets to be efficiently organized, aggregated, and analysed.

One of the main advantages of H3 is its multi-resolution structure. Unlike approaches based exclusively on administrative boundaries or conventional square grids, H3 provides a hierarchical spatial framework through which geographical information can be examined at different levels of detail. The system supports 16 resolution levels, from resolution 0, which represents relatively large geographical areas, to resolution 15, which provides a much finer spatial subdivision. With each increase in resolution, the average cell area decreases by approximately a factor of seven.

The total number of H3 cells at resolution $r$ is expressed as:

\begin{equation}
    C(r)=2+120\times 7^r
\end{equation}

where $C(r)$ represents the total number of cells at the specified resolution across the global H3 grid.

For this study, resolution 8 was selected to establish a consistent spatial framework for examining building density across Amsterdam and Utrecht. At this resolution, the average cell area is approximately $0.7373$ km$^2$, although the actual area of individual cells varies geographically.

Each building matching group was assigned to an H3 cell according to the centroid of its corresponding 3D BAG reference geometry. For one-to-one relationships, the centroid of the individual reference building was used. In cases involving multiple reference buildings, the centroid was calculated from the union of the corresponding reference polygons.

This aggregation strategy provides a common geographical basis for examining differences in geometric and vertical agreement between GBA and 3D BAG across areas with varying building densities. By using a hierarchical grid rather than predefined administrative or neighbourhood boundaries, the analysis can also compare spatial performance across neighbouring geographical units within a consistent indexing framework.

\subsection{H3-based Urban Density Analysis}

Urban density was examined using the H3 hierarchical indexing system at resolution 8. Each matching group was assigned to the H3 cell containing the centroid of its 3D BAG reference geometry. The centroid of an individual reference building was used for one-to-one groups, while the centroid of the union geometry of the reference polygons was used for groups involving multiple reference buildings.

For the purposes of this analysis, building density was defined as the number of 3D BAG reference buildings assigned to each occupied H3 cell. The median number of reference buildings per occupied cell was then used to establish the threshold separating the two density classes. Based on this threshold, cells containing at least 130 reference buildings were categorized as \textbf{Dense}, while those with fewer than 130 reference buildings were classified as \textbf{Sparse}.

Across the study area, 877 H3 cells contained at least one assigned building. Among these, 874 cells included at least one matched group and were therefore retained for the spatial performance analysis. The remaining three occupied cells contained no matched groups and were excluded from this stage of the evaluation.

An important distinction in this classification is that density was calculated from the number of individual 3D BAG reference buildings, not from the number of matching groups assigned to each cell. This distinction is necessary because a single matching group may contain multiple reference buildings. Consequently, using matching-group counts as a substitute for building counts could produce a different representation of urban density.

\begin{figure}[htbp]
    \centering
    \includegraphics[width=0.9\linewidth]{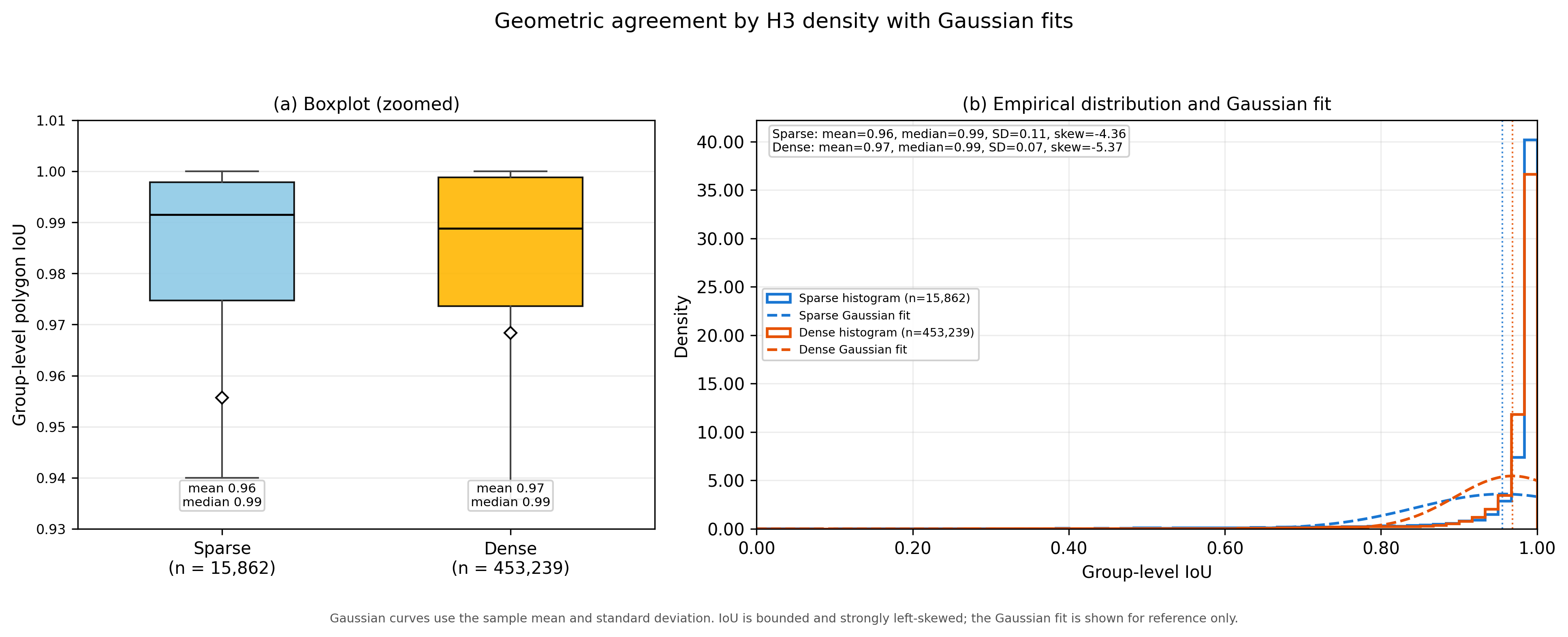}
    \caption{Group-level polygon IoU by H3 density class (Sparse vs. Dense): (a) boxplot and (b) empirical density with Gaussian fit. H3 classes are defined by the median number of 3DBAG reference buildings per occupied H3 cell (130). Boxes show the interquartile range, horizontal lines the median, diamonds the mean, and whiskers 1.5$\times$IQR; outliers are not displayed. Sample sizes are 15,862 (Sparse) and 453,239 (Dense) groups. Gaussian curves use the sample mean and standard deviation. IoU is bounded and strongly left-skewed; the Gaussian curve is therefore shown as a reference overlay, not as an adequate distributional model.}
    \label{fig:iou_density}
\end{figure}

\begin{figure}[htbp]
    \centering
    \includegraphics[width=0.9\linewidth]{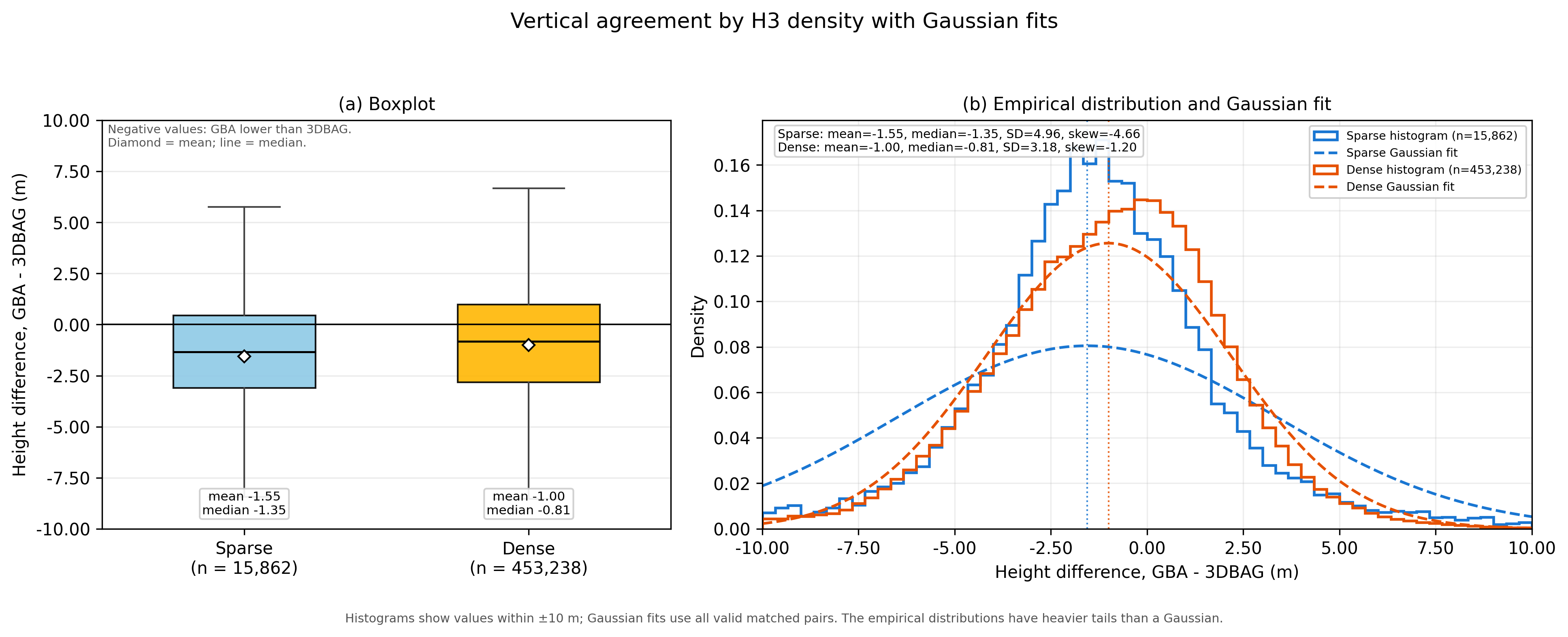}
    \caption{Signed building-height difference (GBA $-$ 3DBAG) by H3 density class (Sparse vs. Dense): (a) boxplot and (b) empirical density with Gaussian fit. Negative values indicate that GBA heights are lower than the 3DBAG reference. Boxes show the interquartile range, horizontal lines the median, diamonds the mean, and whiskers 1.5$\times$IQR; outliers are not displayed. Sample sizes are 15,862 (Sparse) and 453,238 (Dense) matched groups with valid heights. Histograms show values within $\pm$10 m; Gaussian fits use all valid matched pairs. The empirical distributions have heavier tails than a Gaussian; the normal curves are reference overlays only.}
    \label{fig:height_error_density}
\end{figure}

% =========================================================
\section{Results}
% =========================================================

\subsection{Overall Dataset Comparison}

The comparison reveals a high degree of geometric agreement between the GlobalBuildingAtlas (GBA) and the 3D BAG reference within the evaluated matching groups. In terms of total feature count, GBA contains 512,325 building records, whereas 3D BAG includes 474,635 records. This corresponds to a positive difference of 7.94\% in the number of building records reported by GBA relative to the reference dataset.

\subsection{Structural Matching Analysis}

The spatial matching procedure identified 469,101 matched groups across the two datasets. The majority of these groups followed a one-to-one correspondence, accounting for 465,847 matches. The remaining matched groups comprised 1,232 many-to-one relationships, 1,424 one-to-many relationships, and 598 many-to-many relationships.

In addition to these matched configurations, the analysis identified 1,944 reference features with no qualifying match in GBA, which were classified as false negatives. Conversely, 39,748 GBA features had no qualifying correspondence in 3D BAG and were therefore classified as false positives.

\clearpage

\begin{table}[H]
    \centering
    \caption{Quantitative comparison metrics between GBA and 3D BAG datasets.}
    \label{tab:quantitative_metrics}
    \begin{tabular}{lr}
        \hline
        \textbf{Metric} & \textbf{GBA vs. 3D BAG} \\
        \hline
        Reference buildings & 474,635 \\
        Comparison buildings & 512,325 \\
        Building count difference (\%) & 7.94 \\
        Mean group IoU & 0.9680 \\
        Mean group F1 & 0.9818 \\
        Mean group precision & 0.9839 \\
        Mean group recall & 0.9826 \\
        Height MAE (m) & 2.4676 \\
        Height RMSE (m) & 3.4100 \\
        \hline
    \end{tabular}
\end{table}

\vspace{0.75em}
\begin{minipage}{0.95\linewidth}
The distribution of matching relationships indicates that the correspondence between GBA and 3D BAG is predominantly one-to-one. However, a smaller number of groups exhibit more complex spatial relationships, reflecting differences in how individual buildings are segmented or combined in the two datasets. Unmatched features are considerably more frequent in GBA than in the reference dataset, suggesting differences in their respective building coverage. These structural patterns provide useful context for understanding the overall geometric agreement and highlight why total feature counts alone are insufficient for evaluating dataset consistency.
\end{minipage}

\vspace{1em}
\begin{table}[H]
    \centering
    \caption{Distribution of matching categories and corresponding feature counts between the datasets.}
    \label{tab:matching_categories}
    \begin{tabular}{llr}
        \hline
        \textbf{Matching category} & \textbf{Description / type} & \textbf{Unit count} \\
        \hline
        One-to-one & Matching groups & 465,847 \\
        Many-to-one & Matching groups & 1,232 \\
        One-to-many & Matching groups & 1,424 \\
        Many-to-many & Matching groups & 598 \\
        False negatives & Reference features & 1,944 \\
        False positives & Comparison features & 39,748 \\
        \hline
    \end{tabular}
\end{table}

\subsection{Urban Density Analysis}

The H3-based density classification at resolution 8 divided the 874 cells included in the spatial performance analysis into two groups: 435 Sparse cells and 439 Dense cells. Together, these cells accounted for 469,101 matched groups.

The distribution of matching groups across the two density classes was highly uneven. Sparse cells contained 15,862 matched groups, whereas Dense cells accounted for 453,239 groups. This indicates that the majority of matched groups were concentrated in areas classified as Dense according to the reference-building count threshold.

\begin{table}[H]
    \centering
    \caption{Performance metrics across Sparse and Dense H3 density classes.}
    \label{tab:density_metrics}
    \resizebox{\textwidth}{!}{%
    \begin{tabular}{lcccccccc}
        \hline
        \textbf{Density} &
        \textbf{H3 Cells} &
        \textbf{Matched Groups} &
        \textbf{Mean IoU} &
        \textbf{Median IoU} &
        \textbf{Mean Signed Err. (m)} &
        \textbf{Median Signed Err. (m)} &
        \textbf{Mean Abs. Err. (m)} &
        \textbf{RMSE (m)} \\
        \hline
        Sparse & 435 & 15,862 & 0.9557 & 0.9915 & -1.5549 & -1.3455 & 3.0705 & 5.1947 \\
        Dense  & 439 & 453,239 & 0.9684 & 0.9888 & -1.0025 & -0.8140 & 2.4465 & 3.3303 \\
        \hline
    \end{tabular}%
    }
\end{table}

\clearpage
\begin{figure}[H]
    \centering
    \includegraphics[width=\linewidth]{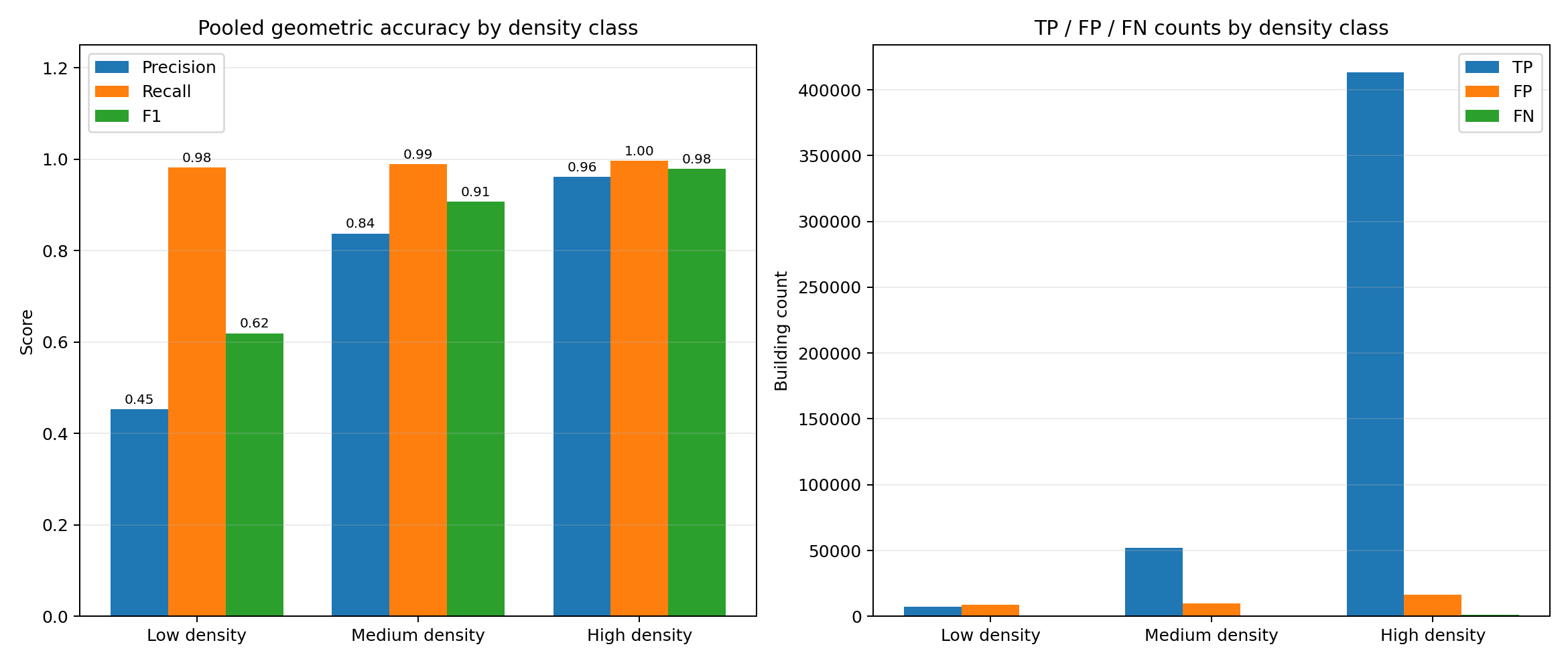}
    \caption{Geometric accuracy by density class (250 m square grid). (a) Pooled precision, recall, and F1 per density class; (b) TP, FP, and FN counts. Density classes are defined by the 33rd and 66th percentiles of reference-building density over non-empty cells (128 and 1,152 buildings/km\textsuperscript{2}; EPSG:28992). TP and FN are counted per 3DBAG reference building and FP per unmatched GBA building; 4,125 FP located in empty (unclassified) cells are not assigned to a density class. Precision increases from 0.45 (low density) to 0.84 (medium density) and 0.96 (high density), while recall remains at least 0.98 in all classes. This square-grid analysis is complementary to the H3-based Sparse/Dense analysis in Section 6.3.}
    \label{fig:geometric_accuracy_density}
\end{figure}

\begin{figure}[H]
    \centering
    \includegraphics[width=\linewidth]{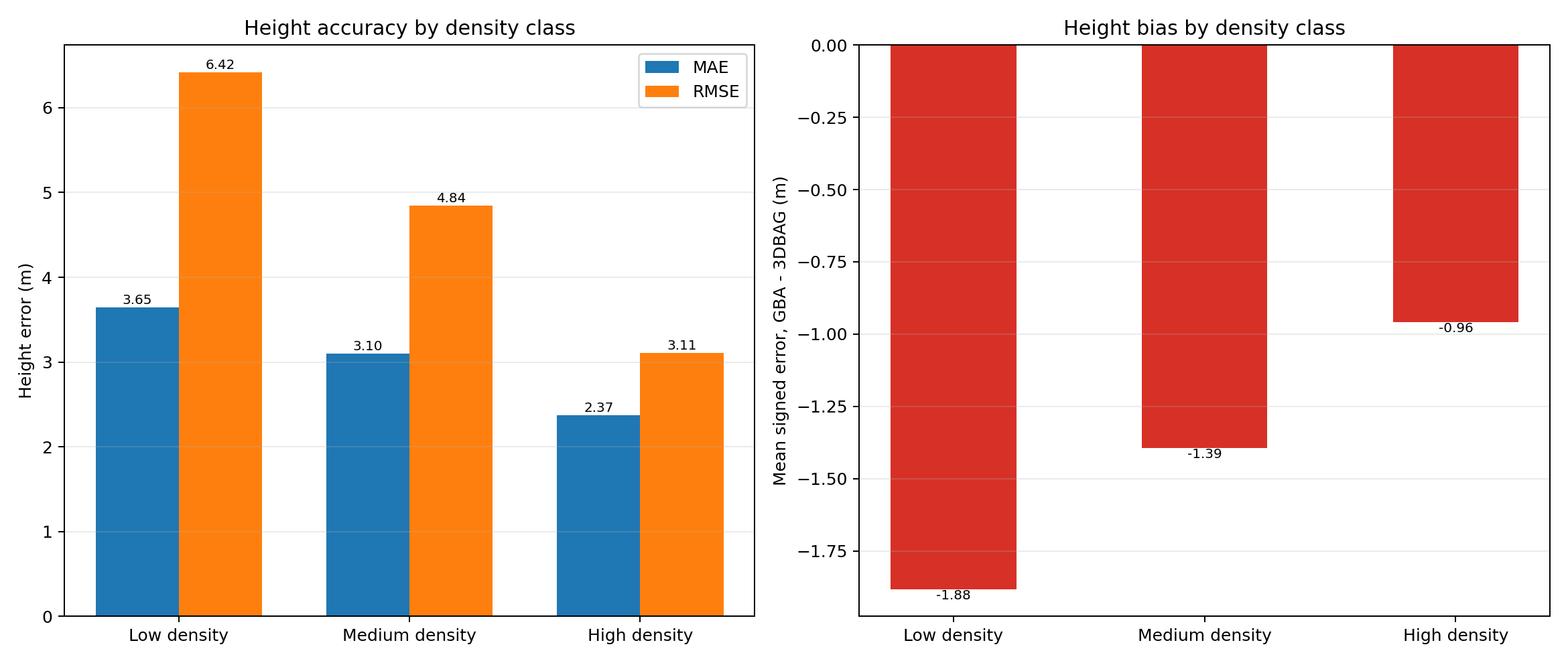}
    \caption{Height agreement by density class (250 m square grid). (a) Height MAE and RMSE per density class; (b) mean signed height error (GBA - 3DBAG). Matched groups with valid heights: 7,198 (low density), 50,932 (medium density), and 410,970 (high density). Negative values indicate that GBA heights are lower than the 3DBAG reference. MAE decreases from 3.65 m to 2.37 m and the mean signed error from -1.88 m to -0.96 m as density increases. This square-grid analysis is complementary to the H3-based Sparse/Dense analysis in Section 6.3.}
    \label{fig:height_agreement_density}
\end{figure}
\clearpage

\begin{figure}[H]
    \centering
    \includegraphics[width=\linewidth]{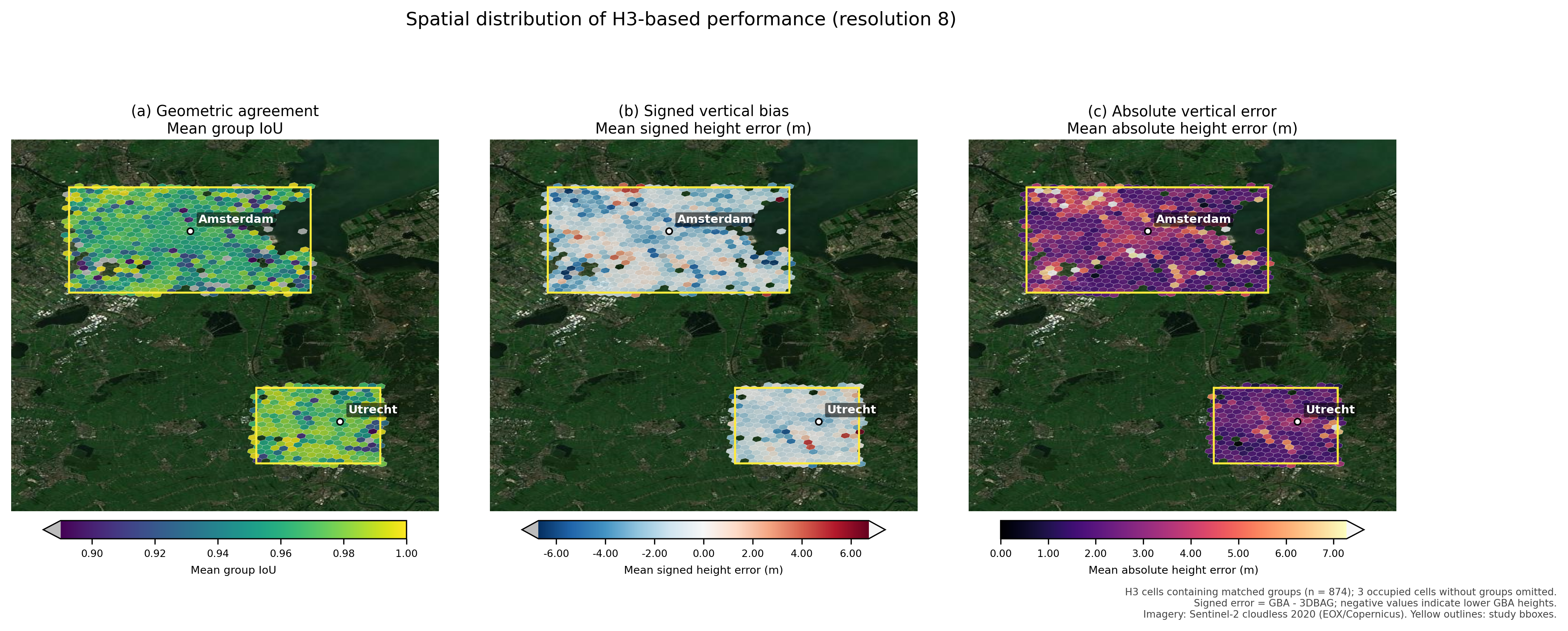}
    \caption{Spatial distribution of H3-based performance: (a) mean group IoU, (b) mean signed height error, and (c) mean absolute height error. The figure shows 874 H3 cells containing matched groups; three occupied cells without groups were omitted. Signed error is GBA $-$ 3DBAG, with negative values indicating lower GBA heights. Basemap: Sentinel-2 cloudless 2020 (EOX/Copernicus); yellow outlines indicate the study bounding boxes.}
    \label{fig:h3_spatial_performance}
\end{figure}

\subsection{Geometric Aggregation and Vertical Representation in GBA.LoD1}

During the visual inspection of the GBA.LoD1 dataset, instances of geometric aggregation were observed in which multiple distinct building footprints appeared to be represented by a single GBA.LoD1 feature. In the matching results, 36 groups contained four distinct 3DBAG buildings matched to a single GBA.LoD1 feature. In most of these groups, the constituent footprints are adjacent or touching rather than spatially isolated, so the aggregation concerns distinct building units rather than disconnected footprints.

This observation highlights a potential limitation in the instance-level geometric representation of the GBA.LoD1 dataset. GBA.LoD1 provides a single height value per footprint, and the online download code documents this value as the maximum height within the footprint. However, the code does not derive this maximum from the constituent buildings, and the 3DBAG reference height for a matched group is computed as the area-weighted average of its buildings, not as their maximum. Although the resulting feature provides a unified representation of the corresponding built-up area, the GBA representation does not preserve the individual geometric and vertical characteristics of all constituent buildings. In particular, shorter buildings within an aggregated footprint may lose their individual height representation because the single GBA height is used for the whole feature, while their 3DBAG counterparts retain individual footprints and heights. The aggregated outline may also differ from the original building-level delineation.

Such many-to-one cases can influence both geometric and vertical assessment, particularly when evaluating building-level correspondence, footprint consistency, and height accuracy against reference datasets. They are explicitly reported in the comparison as many-to-one (merged) groups. Therefore, these observations should be considered when interpreting the comparison results, as differences may reflect not only prediction errors but also variations in building representation and geometric aggregation.

% =========================================================
\section{Discussion}
% =========================================================

The findings suggest that a global, satellite-derived building dataset such as the GlobalBuildingAtlas (GBA) can offer a useful representation of building footprints, even in regions where detailed national datasets are available for comparison. Nevertheless, the structural matching results demonstrate that the quality and consistency of building datasets cannot be adequately assessed through total feature counts alone. Understanding how individual features correspond across datasets is equally important, particularly when their geometric representations differ.

The group-based matching approach proved relevant for identifying these differences in building representation. Depending on the segmentation and aggregation strategies adopted by each dataset, one building in the reference data may correspond to several polygons in the comparison data, or multiple reference buildings may be represented by a single comparison polygon. Such relationships reveal structural differences that would remain hidden if the evaluation relied solely on a direct comparison of building counts or individual polygon pairs.

The vertical assessment adds another dimension to the comparison by examining how building-height information differs between the two products. However, the interpretation of these results requires consideration of the height definitions and source information used by each dataset. Since GBA and 3D BAG do not necessarily represent building height in exactly the same way, the calculated errors reflect differences between their respective height attributes rather than providing a direct measure of absolute height accuracy.

The H3-based analysis further extends the evaluation by examining geometric and vertical agreement across spatial units characterized by different building densities. Using a consistent hierarchical indexing system makes it possible to investigate spatial patterns without depending on predefined administrative boundaries. This provides a flexible basis for comparing dataset performance across different urban environments.

Despite these advantages, density-related findings should be interpreted in relation to the spatial resolution selected for the H3 grid and the use of reference-building counts as the indicator of urban density. Both factors influence how buildings are distributed across spatial cells and, consequently, how differences in dataset agreement are represented.

% =========================================================
\section{Limitations}
% =========================================================

Several limitations should be considered when interpreting the results of this study.

First, 3D BAG serves as the reference framework rather than an independently verified representation of absolute ground truth. The reported geometric and vertical results therefore describe the degree of agreement between GBA and 3D BAG. They should not be interpreted as definitive estimates of the absolute accuracy of either dataset.

Second, differences in data acquisition dates may introduce temporal inconsistencies into the comparison. Buildings constructed, demolished, or modified between the respective acquisition periods may appear as geometric or vertical discrepancies, even when those differences are related to changes in the built environment rather than limitations in the datasets themselves.

Third, the height attributes available in the two datasets are not necessarily based on identical definitions. This study compares the GBA LoD1 height attribute with the 3D BAG LoD1.2 site height, calculated from roof and base elevations. Differences in the underlying height representations may therefore contribute to the observed vertical errors and should be considered when interpreting the results.

Finally, the H3-based density analysis is influenced by several methodological choices, including the selected grid resolution, the threshold used to distinguish Dense and Sparse areas, and the procedure for assigning matching groups to individual spatial cells. Applying alternative resolutions, classification thresholds, or density indicators could produce different spatial distributions and potentially alter the observed patterns of geometric and vertical agreement.

% =========================================================
\section{Conclusion}
% =========================================================

This study provides a comparative assessment of the GlobalBuildingAtlas (GBA) using the Dutch 3D BAG dataset as a national reference framework across two urban areas, Amsterdam and Utrecht. The evaluation combines geometric matching, structural relationship analysis, vertical comparison, and H3-based spatial aggregation to examine different aspects of consistency between the two building datasets.

The results indicate a substantial degree of geometric agreement within the evaluated matching groups, while also revealing differences in building representation and feature coverage. In particular, the structural analysis highlights the importance of considering one-to-one, many-to-one, one-to-many, and many-to-many relationships when comparing building datasets. These relationships provide information that cannot be captured through differences in total building counts alone.

The vertical assessment offers a complementary view by identifying discrepancies between the height attributes provided by GBA and 3D BAG. However, because the datasets use different height representations, these differences should be understood as inter-dataset disagreement rather than independent measurements of absolute height accuracy.

Furthermore, the H3-based analysis establishes a consistent spatial framework for investigating how geometric and vertical agreement is distributed across urban environments with different building densities. The results also demonstrate the importance of considering spatial resolution and density definitions when interpreting these patterns.

Overall, the study shows that evaluating global building datasets requires more than a comparison of feature counts or footprint overlap. Combining geometric, structural, and vertical indicators provides a broader basis for understanding how global building products correspond to detailed national datasets and for assessing their potential suitability for urban-scale geospatial applications.

\subsection{Future Work}

Several directions could be explored to extend the present study and improve the evaluation of global building datasets:

\begin{enumerate}
    \item \textbf{Integration of Self-Supervised Learning:} Future research could investigate the incorporation of Self-Supervised Learning (SSL) techniques into the GlobalBuildingAtlas production pipeline. Such approaches may improve feature representations, reduce dependence on labelled training samples, and potentially enhance building segmentation and height estimation.
    \item \textbf{Expansion of the study area:} Applying the evaluation framework to additional Dutch cities and larger geographical regions would help determine whether the observed patterns are consistent across different urban structures and settlement types.
    \item \textbf{Sensitivity analysis of matching parameters:} Examining how alternative spatial matching thresholds influence geometric metrics and structural classifications could provide a clearer understanding of the robustness of the proposed matching procedure.
    \item \textbf{Alternative H3 resolutions and density measures:} Testing different H3 resolutions and urban density classification methods could reveal how spatial scale affects the distribution and interpretation of geometric and vertical agreement.
    \item \textbf{Investigation of temporal inconsistencies:} Further work could examine the influence of differences in dataset acquisition dates, particularly in areas that have experienced substantial construction, demolition, or building modification.
    \item \textbf{Detailed analysis of building heights and roof characteristics:} Comparing building-level height distributions and roof representation characteristics could provide additional insight into the sources of vertical disagreement between global and national building products.
\end{enumerate}

% =========================================================
\section{References}
% =========================================================

\begin{enumerate}

    \item Zhu, X. X., Chen, S., Zhang, F., Shi, Y., and Wang, Y. (2025).
    GlobalBuildingAtlas: GBA.LoD1 dataset.
    Hugging Face Datasets.
    \url{https://huggingface.co/datasets/zhu-xlab/GBA.LoD1}

    \item Zhu, X. X., Chen, S., Zhang, F., Shi, Y., and Wang, Y. (2025).
    GlobalBuildingAtlas: GBA.ODbLPolygon dataset.
    Hugging Face Datasets.
    DOI: 10.57967/hf/6771.
    \url{https://huggingface.co/datasets/zhu-xlab/GBA.ODbLPolygon}

    \item Zhu, X. X., Chen, S., Zhang, F., Shi, Y., and Wang, Y. (2025).
    GlobalBuildingAtlas: An open global and complete dataset of building polygons, heights and LoD1 3D models.
    \textit{Earth System Science Data}, 17(12), 6647--6668.
    \url{https://doi.org/10.5194/essd-17-6647-2025}

    \item 3D BAG.
    Data Layers and Height Attribute Definitions.
    3DBAG Documentation.
    \url{https://docs.3dbag.nl/en/schema/layers/}
    Accessed: [date].
    
    \item 3D Geoinformation Research Group, TU Delft, and 3DGI.
    3D BAG v2025.09.03 [Dataset].
    \url{https://3dbag.nl/}

    \item Uber Technologies.
    H3: A Hierarchical Hexagonal Geospatial Indexing System.
    H3 Documentation.
    \url{https://h3geo.org/docs/core-library/overview/}

    \item 3D-buildlings.
    3DBAG--GBA comparison: Code and analysis repository.
    GitHub.
    \url{https://github.com/3D-buildlings/3DBAG_GBA_comparison}

\end{enumerate}

\end{document}